\documentclass{article}

\usepackage{arxiv}

\usepackage[utf8]{inputenc} 
\usepackage[T1]{fontenc}    
\usepackage{hyperref}       
\hypersetup{
    colorlinks=true,
    linkcolor=black,
    citecolor=blue!50!black,
    urlcolor=blue!50!black
}
\usepackage{url}            
\usepackage{booktabs}       
\usepackage{amsfonts}       
\usepackage{nicefrac}       
\usepackage{microtype}      
\usepackage{lipsum}		
\usepackage{graphicx}
\usepackage{natbib}
\usepackage{doi}
\usepackage{enumitem}
\usepackage{amsmath}
\newtheorem{corollary}{Corollary}
\usepackage{subcaption}

\title{Not All Errors Are Final: Hallucination Mitigation as Trajectory Search in Diffusion Language Models}

\author{
  Sike Xiang\textsuperscript{1},
  Yuqicheng Zhu\textsuperscript{2},
  Bohang Sun\textsuperscript{3},
  Amir Atapour-Abarghouei\textsuperscript{1},
  Jialin Yu\textsuperscript{4,5}\thanks{Corresponding author: yu.jialin@outlook.com}
  \\[5pt]
  \textsuperscript{1}Durham University
  \quad
  \textsuperscript{2}University of Oslo \\
  \textsuperscript{3}University of Cambridge
  \quad
  \textsuperscript{4}University of Bath \\
  \textsuperscript{5}University of Oxford
}

\hypersetup{
  pdftitle={Not All Errors Are Final: Hallucination Mitigation as Trajectory Search in Diffusion Language Models},
  pdfsubject={Hallucination mitigation in diffusion language models},
  pdfauthor={Sike Xiang, Yuqicheng Zhu, Bohang Sun, Amir Atapour-Abarghouei, Jialin Yu},
  pdfkeywords={diffusion language models, hallucination mitigation, trajectory search, factual question answering, Learn Then Test}
}

\begin{document}
\maketitle

\begin{abstract}
Diffusion large language models (dLLMs) generate answers through iterative denoising, where an incorrect answer along one trajectory does not necessarily preclude a correct answer along another. A phrase-level reachability analysis on Dream shows that the reference answer remains latently reachable for 15.04\% of default errors on SimpleQA at a candidate depth of 20. However, we observe a temporal asymmetry: factual errors are easier to detect late in denoising, when corrective interventions have already become less effective. 

Motivated by these findings, we formulate hallucination mitigation as a selective trajectory search problem and introduce ReTrace, a framework that uses late-stage evidence from previous trajectories to guide early interventions in subsequent runs. ReTrace reassesses alternative trajectories without access to gold answers and uses Learn Then Test (LTT) to select search policies under constraints on detection misses among recoverable errors and harm to originally correct answers. On SimpleQA with Dream, ReTrace corrects 60 default errors while damaging only two correct responses, raising accuracy from 2.66\% to 9.35\%. Experiments across multiple dLLM backbones and factual question answering benchmarks demonstrate the potential of trajectory search for hallucination mitigation without updating backbone parameters or accessing external knowledge at inference time.
\end{abstract}


\section{Introduction}

Diffusion language models (dLLMs) generate text by iteratively refining a partially masked sequence rather than predicting tokens from left to right. LLaDA~\cite{nie2025llada} and Dream~\cite{ye2025dream} demonstrate parallel decoding, bidirectional context modelling, arbitrary-order generation and flexible infilling. The ability to revise intermediate generation states opens up new opportunities for hallucination mitigation. An incorrect answer produced along one denoising trajectory does not necessarily preclude the same frozen model from generating a correct answer along another. This raises a natural question: \textit{can we mitigate hallucinations by searching for alternative denoising trajectories without updating the underlying model}?


\begin{figure}[t]
  \centering
  \includegraphics[width=0.55\linewidth]{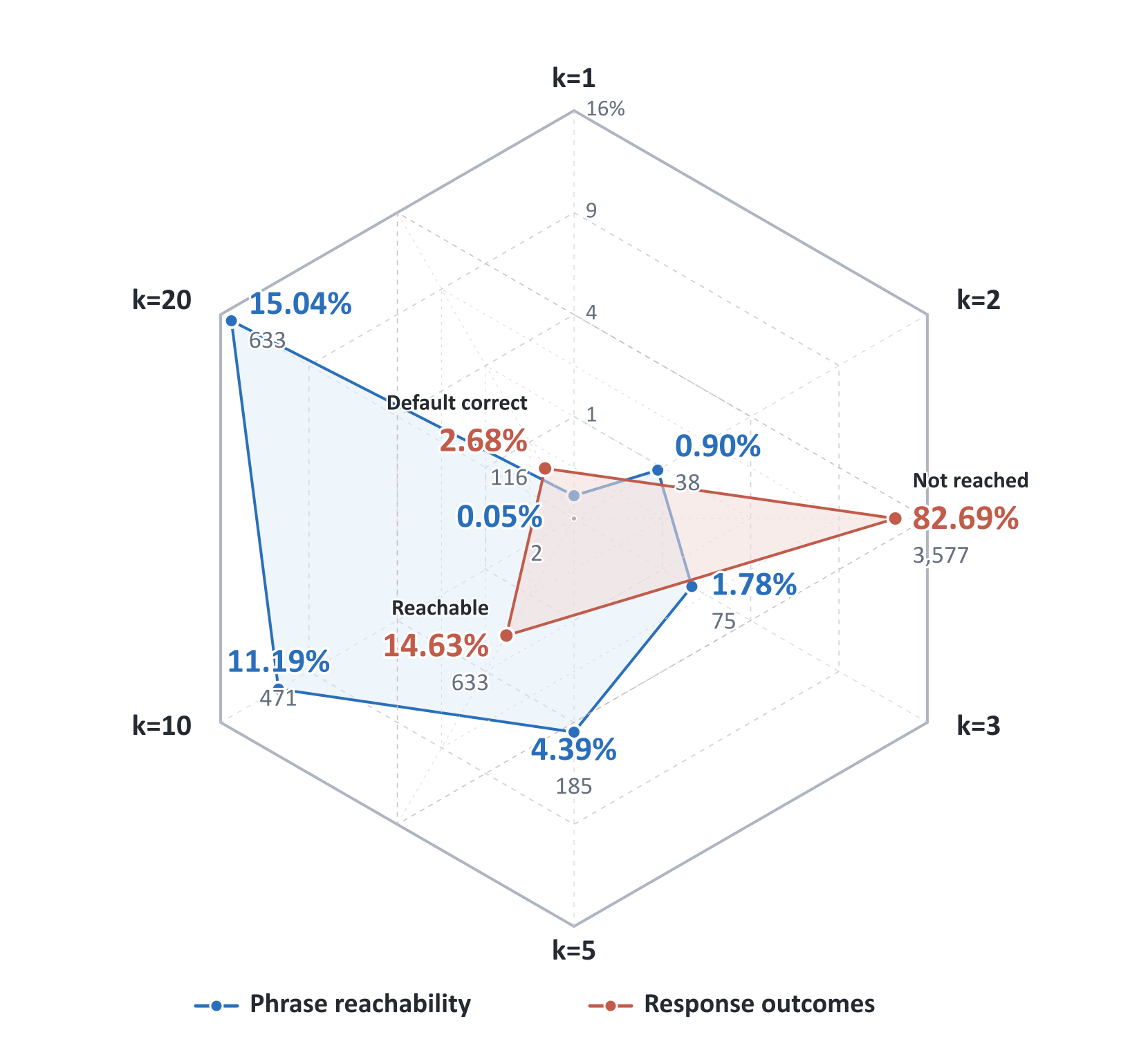}
  \caption{
  Phrase-level latent reachability in Dream. Blue reports the proportion of 4,210 default errors for which the reference answer remains reachable as candidate depth \(k\) increases, reaching 633 cases (15.04\%) at \(k=20\). Red summarises default correct, latently reachable and not reached outcomes over all 4,326 responses. Labels give percentages and sample counts. The two layers use independent square-root radial scales.
  }
  \label{fig:teaser}
\end{figure}

Intermediate denoising states can retain information that does not appear in the final answer. TraceDet~\cite{chang2025tracedet}, DynHD~\cite{qian2026dynhd} and HIVE~\cite{zhao2026hive} show that action traces, uncertainty dynamics and hidden states carry factuality signals during denoising. Motivated by these findings, we investigate whether the intermediate candidate space retains the correct answer even when default generation fails. We audit 4,210 default errors produced by Dream on SimpleQA. A phrase is considered latently reachable at depth \(k\) when its first token lies among the top-\(k\) candidates and every subsequent token remains within the top-\(k\) under teacher forcing. At \(k=20\), 633 errors satisfy this criterion, corresponding to 15.04\% (Fig.~\ref{fig:teaser}). Although latent reachability does not guarantee successful recovery, this observation motivates the exploration of alternative denoising trajectories for hallucination mitigation.




The practical challenge, however, is to determine when and how to explore alternative trajectories without access to the correct answer. Detection methods identify unreliable outputs or risky trajectories but do not directly address how to correct them. Existing approaches to trajectory intervention include RemeDi~\cite{huang2025remedi} and ME-DLM~\cite{ren2026medlm}, which use remasking and edit-based refinement, as well as Order Token Search~\cite{shen2026ordertoken} and DINGO~\cite{suresh2025dingo}, which search generation trajectories or enforce decoding constraints. Although these methods can revise or search denoising trajectories, it remains unclear how factuality signals can guide such search and how to balance its potential benefits against the risk of damaging already correct outputs.

Motivated by these observations, we formulate \textit{hallucination mitigation in dLLMs as a selective trajectory search problem}. Each denoising run follows one candidate trajectory and returns its endpoint as the answer. The objective is to find a more reliable trajectory when the default generation is likely to be incorrect, while preserving answers that are already correct. The scope of such mitigation is naturally limited by the available intervention space and computational budget. Within these limits, we define a default error as trajectory recoverable if an alternative complete trajectory of the same frozen model produces the correct final answer.



Our experiments reveal a temporal asymmetry in denoising: factual errors are easier to detect at later stages, whereas corrective interventions are more effective at earlier stages (Fig.~\ref{fig:step_analysis}). By the time an error can be reliably detected, the most effective point for intervention may have already passed. To address this challenge, we introduce ReTrace, a risk-controlled trajectory search framework for hallucination mitigation in dLLMs. ReTrace uses late trajectory risk to trigger a new denoising run and token-level evidence from previous trajectories to guide early intervention. It reassesses candidates without gold answers until one satisfies its risk criterion or the search budget is exhausted.

However, searching alternative trajectories may also introduce errors into originally correct answers. To balance the benefits and risks of search, we use Learn Then Test (LTT)~\cite{angelopoulos2021ltt} to select policies under model-specific limits on detection misses among trajectory-recoverable errors and harm to default-correct outputs. On SimpleQA with Dream, ReTrace corrects 60 default errors while damaging two correct outputs, increasing accuracy from 2.66\% to 9.35\%. Improvements across multiple dLLM backbones and factual question answering benchmarks further demonstrate the effectiveness of trajectory search for hallucination mitigation without updating backbone parameters or accessing external knowledge at inference time.

Our primary contributions are as follows:
\begin{enumerate}[label=(\roman*)]
\item We formulate hallucination mitigation in dLLMs as a selective trajectory search problem and introduce trajectory recoverability to characterise errors that can be corrected within a specified intervention space and computational budget. 


\item We identify a temporal asymmetry between factual error detection and corrective intervention in dLLMs. Building on this observation, we develop ReTrace, a risk-controlled selective trajectory search framework that uses late trajectory evidence to guide early intervention in subsequent denoising runs. LTT selects policies with finite-sample control of detection miss and harm risks.

\item Across multiple dLLM backbones and factual question answering benchmarks, we demonstrate the effectiveness of trajectory search for hallucination mitigation without updating backbone parameters or accessing external knowledge at inference time.
\end{enumerate}

\section{Related Work}
\label{sec:relatedwork}

\subsection{Diffusion Language Models and Trajectory Control}

Discrete diffusion language models define a forward corruption process and generate text by learning to reverse it. Early work established diffusion over discrete state spaces, while SEDD and MDLM improved training objectives and generation quality~\cite{austin2021structured, lou2024sedd, sahoo2024mdlm}. LLaDA~\cite{nie2025llada} and Dream~\cite{ye2025dream} subsequently scaled this paradigm to large-scale language modelling. Repeated token revision makes the denoising trajectory a natural target for inference-time control. RemeDi and ME-DLM preserve revisability through remasking and edit-based refinement~\cite{huang2025remedi, ren2026medlm}. Order Token Search jointly searches generation orders and token values, while DINGO enforces formal decoding constraints~\cite{shen2026ordertoken, suresh2025dingo}. TraceLock instead learns when a proposed token should be committed from its future stability while keeping the backbone frozen~\cite{sun2026tracelock}. These methods establish that denoising trajectories can be revised, searched or selectively committed~\cite{yao2026follow, bai2026prism}. Their objectives primarily concern generation quality, efficiency, constraint satisfaction or future stability, rather than selectively searching alternative trajectories to mitigate factual errors.

\subsection{Factual Error Detection and Risk-Controlled Intervention}

Factual error detection asks what model outputs and internal states reveal about reliability. Semantic entropy groups equivalent answers to estimate output uncertainty, while hidden-state probes assess factual reliability from internal activations~\cite{farquhar2024semantic, azaria2023internal}. Both were developed mainly for autoregressive models. In dLLMs, Lost in Diffusion documents distinct hallucination patterns~\cite{guo2026lost}, TraceDet extracts informative action subtraces~\cite{chang2025tracedet}, and DynHD and HIVE model uncertainty dynamics and hidden-state evidence~\cite{qian2026dynhd, zhao2026hive}. These methods show that intermediate denoising states carry factuality signals beyond the final answer~\cite{song2026when}, but leave open how such signals can guide the search for more reliable generation trajectories. Related approaches intervene on confidence or factuality from different directions. RALC calibrates confidence expressed in generated language~\cite{yeh2026ralc}, while ITI and DoLa modify activations or contrast layer-wise predictions~\cite{li2023iti, chuang2024dola}. LTT selects from a finite, potentially nonmonotonic policy family under prespecified risk constraints~\cite{angelopoulos2021ltt}. ReTrace connects these lines by using persistent trajectory risk to reopen search for trajectory-recoverable errors and gold-free reassessment to evaluate alternative trajectories. LTT selects search policies under constraints on miss and harm risks, while the recoverability protocol provides retrospective labels for calibration and evaluation but is not used at inference time.

\section{Method}
\label{sec:method}

\begin{figure*}[t]
  \centering
  \includegraphics[width=0.85\linewidth]{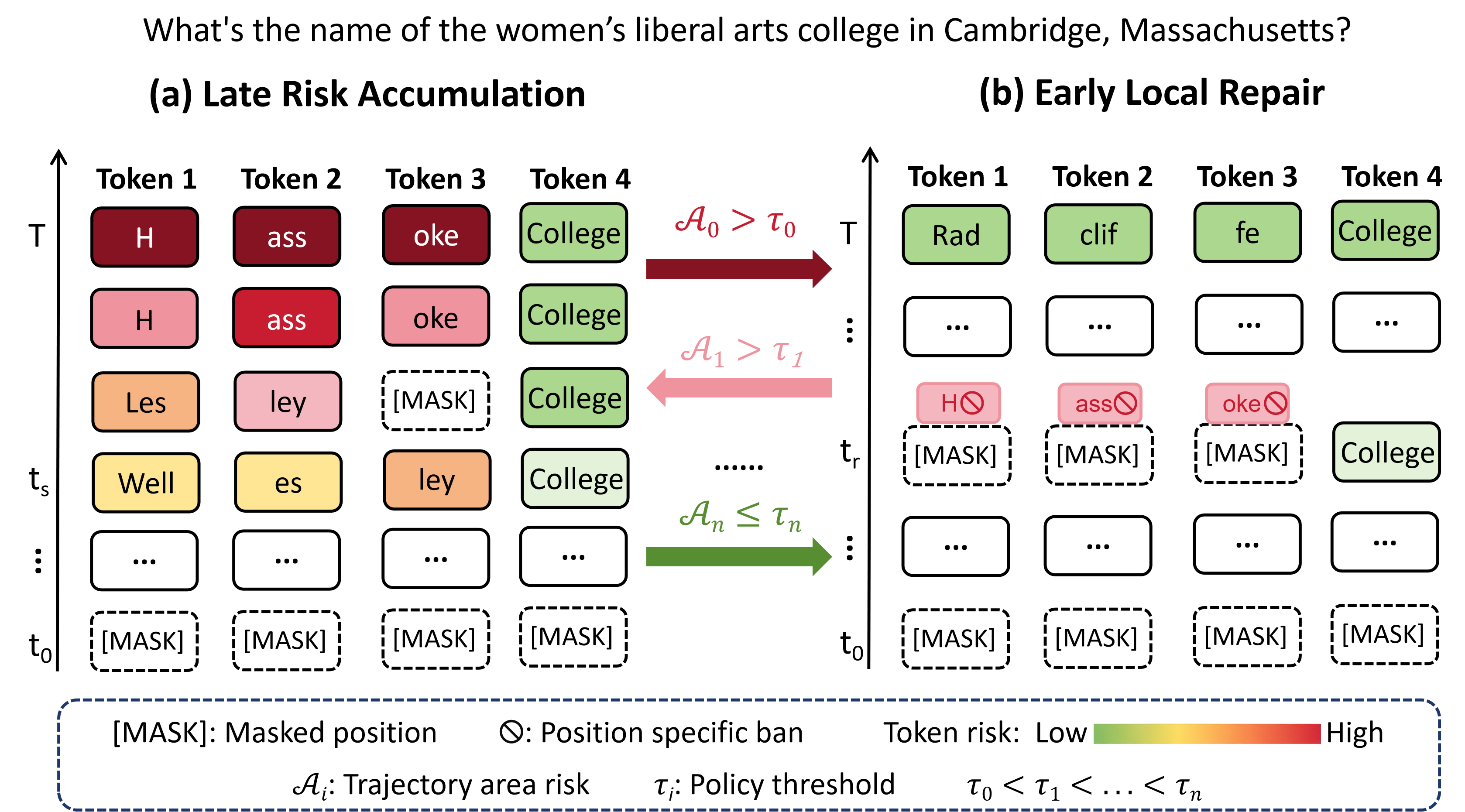}
  \caption{
  Overview of \textsc{ReTrace}. (a) Persistent risk accumulated over the late observation window triggers alternative trajectory search when it exceeds the initial threshold. (b) Each repair starts a new denoising run with cumulative position-specific token bans and remasks selected positions at \(t_r\). Completed candidates are reassessed without gold answers, and search proceeds through the calibrated policy sequence until a candidate satisfies its risk threshold or the budget is exhausted.
  }
  \label{main}
\end{figure*}

\subsection{Problem Formulation}
\label{sec:problem_formulation}

Given an input question \(q\) and a frozen diffusion language model, our objective is to mitigate hallucinations through selective search over alternative denoising trajectories without updating backbone parameters or accessing external knowledge at inference time. Let
\(\mathcal{Z}_i=(x_{i,0},\ldots,x_{i,T})\) denote the trajectory produced by the \(i\)-th denoising run, where \(i=0\) denotes default generation. 

Our recoverability protocol separates default correct cases, trajectory-recoverable errors and errors unrecovered under these conditions. The protocol is applied retrospectively during calibration and evaluation and provides no labels at inference time. Unrecovered means only that the evaluated search did not find a correct trajectory, not that the answer is inaccessible to the model. Each alternative run uses 64 denoising steps and up to 96 output tokens; gold references evaluate completed answers without guiding candidate generation. The intervention space, search budget and label construction are detailed in the supplementary material.

The search decides whether to explore alternative trajectories, how to generate them and when to accept a candidate. As illustrated in Fig.~\ref{main}, persistent late-stage risk triggers a new denoising run from the original prompt, with cumulative local constraints throughout generation and remasking at an earlier step. Candidates are reassessed without gold answers. ReTrace accepts a candidate, proceeds to the next policy round, or returns the default output if none meets its risk criterion.

The finite deployment-policy family spans detection thresholds, repair steps, event selectors, token ban sizes, acceptance thresholds and search budgets. Since stronger interventions need not reduce trajectory risk, LTT~\cite{angelopoulos2021ltt} selects a complete policy under model-specific risk limits fixed before certification.

\subsection{Late Risk Accumulation}
\label{sec:late_risk}

Let \(\mathcal{Z}_i^{\leq t}\) denote the partial trajectory observed by step \(t\). A trace risk estimator \(g\) maps the available trajectory information to a sample-level risk score:
\begin{equation}
s_{i,t}
=
g\!\left(
\phi\!\left(\mathcal{Z}_i^{\leq t}\right)
\right)
\in[0,1],
\label{eq:step_risk}
\end{equation}
where \(\phi(\cdot)\) extracts features from the denoising states and token logits. Neither \(g\) nor \(\phi\) accesses the gold answer at inference time. The sample-level scores are aggregated to determine whether trajectory search should be expanded, while token-level event records provide local evidence for intervention. We implement \(g\) as class-balanced logistic regression on 294 trajectory-prefix features; full feature definitions and training details are provided in the supplementary material.

A single high-risk step may reflect transient uncertainty. ReTrace instead aggregates persistent evidence over a late observation window beginning at \(t_s\). Given a model-specific risk baseline \(\gamma\), the partial trajectory area risk at \(t\geq t_s\) is:
\begin{equation}
\begin{aligned}
\mathcal{A}_i(t)
&=
\frac{1}{t-t_s+1}
\sum_{u=t_s}^{t}
\left[s_{i,u}-\gamma\right]_{+},\\
[x]_{+}
&=
\max(x,0).
\end{aligned}
\label{eq:area_risk}
\end{equation}
This statistic measures the mean excess above \(\gamma\) over the observed window, suppressing brief fluctuations while remaining high when elevated risk persists. Earlier states are excluded because unresolved masks and frequent token revisions make their scores more likely to reflect normal denoising uncertainty. This restriction applies only to detection, since an earlier repair step in a new run may still provide a more effective point for redirecting search.

For the default trajectory, the first detection time is:
\begin{equation}
t_d
=
\min
\left\{
t\geq t_s:
\mathcal{A}_0(t)>\tau_0
\right\},
\label{eq:detection_time}
\end{equation}
where \(\tau_0\) is the initial detection threshold. If no crossing occurs by \(T\), the default output is retained. Otherwise, the default run is paused at \(t_d\), and the local events observed up to that point are used to construct the first intervention. The paused state is retained so that default generation can be completed if no admissible alternative is found.

\subsection{Early Local Repair}
\label{sec:early_repair}

Once the default trajectory is flagged, ReTrace executes an ordered cascade of local repair actions. The \(i\)-th action is:
\begin{equation}
\pi_i
=
\left(
t_r^{(i)},
h_i,
k_i,
\tau_i
\right),
\label{eq:repair_action}
\end{equation}
where \(t_r^{(i)}\) is the repair step, \(h_i\) is a local event selector, \(k_i\) limits the prohibited token candidates at each selected position, and \(\tau_i\) is the acceptance threshold for the resulting trajectory. The selector operates on token revisions, disagreement between current and proposed tokens, and local confidence and entropy evidence recorded along the most recently rejected trajectory. Its complete feature specification is provided in the supplementary material.

At repair round \(i\), \(h_i\) returns newly eligible positions \(\Delta\mathcal{P}_i\) and prohibited token candidates \(\Delta\mathcal{B}_i(p)\). ReTrace accumulates these events across rounds:
\begin{equation}
\begin{aligned}
\mathcal{P}_i
&=
\mathcal{P}_{i-1}
\cup
\Delta\mathcal{P}_i,\\
\mathcal{B}_i(p)
&=
\mathcal{B}_{i-1}(p)
\cup
\Delta\mathcal{B}_i(p),
\end{aligned}
\label{eq:cumulative_ban}
\end{equation}
where \(\mathcal{P}_0=\varnothing\) and
\(\mathcal{B}_0(p)=\varnothing\). Constraints introduced in earlier rounds remain active, while later rounds add events exposed by newly rejected trajectories.

Every repair attempt starts a new denoising run from the original prompt rather than restoring a cached state from a previous trajectory. Position-specific hard bans are applied throughout the new run:
\begin{equation}
\widetilde{\ell}_{i,t,p}(v)
=
\begin{cases}
-\infty,
& v\in\mathcal{B}_i(p),\\
\ell_{i,t,p}(v),
& \mathrm{otherwise},
\end{cases}
\label{eq:hard_ban}
\end{equation}
where \(\ell_{i,t,p}(v)\) is the original logit assigned to token \(v\) at position \(p\). At the designated repair step, every selected position is returned to the mask state:
\begin{equation}
x_{i,t_r^{(i)},p}
\leftarrow
[\mathrm{MASK}],
\qquad
p\in\mathcal{P}_i.
\label{eq:local_remask}
\end{equation}
The cumulative bans remain active before and after remasking, preventing previously identified candidates from reappearing at their original positions.

After repair run \(i\) is completed, ReTrace applies the same trace risk estimator and computes \(\mathcal{A}_i(T)\) using Eq.~\ref{eq:area_risk}. The candidate is accepted without gold answers when:
\begin{equation}
\mathcal{A}_i(T)
\leq
\tau_i.
\label{eq:goldfree_gate}
\end{equation}

Otherwise, ReTrace applies the next event selector to the rejected trajectory, adds newly eligible events to the cumulative constraints, and starts another run. For the deployed Dream/SimpleQA policy, the detection threshold
\(\tau_0\) and the two acceptance thresholds \(\tau_1\) and \(\tau_2\)
satisfy
\begin{equation}
\tau_0 < \tau_1 < \tau_2.
\label{eq:threshold_schedule}
\end{equation}
This ordering does not assume that the repair effects or candidate risks
\(\mathcal{A}_1(T),\ldots,\mathcal{A}_N(T)\) are monotonic. Search stops when a candidate satisfies its threshold, no new eligible event remains, or the policy budget is exhausted. If no candidate is admissible, ReTrace completes the retained default run and returns its output.

\subsection{Risk-Controlled Policy Calibration}
\label{sec:risk_control}

A complete deployment policy contains the initial detection threshold and an ordered cascade of repair actions:
\begin{equation}
\lambda
=
\left(
\tau_0,
\pi_1,\ldots,\pi_{N_\lambda}
\right),
\qquad
\lambda\in\Lambda,
\label{eq:cascade_policy}
\end{equation}
where the finite family \(\Lambda\) contains alternative detection thresholds, repair steps, local event selectors, top \(k\) ban sizes, acceptance thresholds, and policy budgets. The policy family is fixed before statistical certification.

ReTrace controls two complementary risks. Let
\(\mathcal{D}_{\mathrm{tr}}\) and
\(\mathcal{D}_{\mathrm{dc}}\) denote the distributions of trajectory-recoverable errors and default correct cases, respectively. Trajectory-recoverable error labels are established retrospectively by the recoverability protocol on a held-out calibration subset of the training set and are not available to ReTrace at inference time. For
\(Z\sim\mathcal{D}_{\mathrm{tr}}\), let
\(\ell_{\mathrm{miss}}(\lambda;Z)\in\{0,1\}\) indicate that policy \(\lambda\) fails to identify the default trajectory for intervention. For
\(Z\sim\mathcal{D}_{\mathrm{dc}}\), let
\(\ell_{\mathrm{harm}}(\lambda;Z)\in\{0,1\}\) indicate that the deployed output produced by \(\lambda\) is incorrect. The corresponding risks are:
\begin{equation}
\begin{aligned}
R_{\mathrm{miss}}(\lambda)
&=
\mathbb{E}_{Z\sim\mathcal{D}_{\mathrm{tr}}}
\left[
\ell_{\mathrm{miss}}(\lambda;Z)
\right],\\
R_{\mathrm{harm}}(\lambda)
&=
\mathbb{E}_{Z\sim\mathcal{D}_{\mathrm{dc}}}
\left[
\ell_{\mathrm{harm}}(\lambda;Z)
\right].
\end{aligned}
\label{eq:policy_risks}
\end{equation}
The miss risk prevents certification of policies that obtain low harm merely by intervening on very few trajectory-recoverable errors. The harm risk controls unintended changes to answers that are correct by default.

For each risk
\(r\in\{\mathrm{miss},\mathrm{harm}\}\), let
\(\alpha_r\) denote its model-specific upper limit, selected using the fitting subset and fixed before certification. LTT tests:
\begin{equation}
H_{0,\lambda,r}:
R_r(\lambda)>\alpha_r
\label{eq:ltt_hypothesis}
\end{equation}
for every \(\lambda\in\Lambda\).

\begin{corollary}[\citet{angelopoulos2021ltt}]
Suppose that, whenever \(H_{0,\lambda,r}\) is true, the corresponding \(p\)-value \(p_{\lambda,r}\) stochastically dominates the uniform distribution.
Let \(\widehat{\Lambda}\) denote the set of policies whose null hypotheses are rejected by a multiple-testing procedure controlling the family-wise error at level \(\delta\).
Then \(\widehat{\Lambda}\) satisfies
\begin{equation}
\Pr\left(
\sup_{\lambda\in\widehat{\Lambda}} R_r(\lambda)
\leq \alpha_r,
\ \forall r\in\{\mathrm{miss},\mathrm{harm}\}
\right)
\geq 1-\delta,
\end{equation}
where the supremum over an empty set is defined as \(-\infty\).
\end{corollary}

Because both risks are expectations of binary losses, ReTrace uses an exact \emph{one-sided binomial test}. Let \(n_r\) be the number of corresponding calibration examples and define:
\begin{equation}
K_{\lambda,r}
=
\sum_{j=1}^{n_r}
\ell_r(\lambda;Z_j).
\label{eq:ltt_failure_count}
\end{equation}
The finite-sample \(p\)-value is defined as:
\begin{equation}
p_{\lambda,r}
=
\begin{cases}
\displaystyle
\sum_{k=0}^{K_{\lambda,r}}
\binom{n_r}{k}
\alpha_r^k
(1-\alpha_r)^{n_r-k},
&
\displaystyle
\frac{K_{\lambda,r}}{n_r}
\leq
\alpha_r,\\[3mm]
1,
&
\displaystyle
\frac{K_{\lambda,r}}{n_r}
>
\alpha_r.
\end{cases}
\label{eq:binomial_pvalue}
\end{equation}

\begin{table*}[t]
\centering
\small
\resizebox{\linewidth}{!}{%
  \begin{tabular}{l|c|ccccc}
    \toprule
    Method & Year & Risk Rate
    & Error Recall $\uparrow$
    & False Positive Rate $\downarrow$
    & Balanced Accuracy $\uparrow$
    & MCC $\uparrow$ \\
    \midrule
    LN Entropy~\cite{farquhar2024semantic}
    & 2024 & 0.0947 & 0.0973 & \textbf{0.0000} & 0.5486 & 0.053 \\
    Semantic Entropy~\cite{farquhar2024semantic}
    & 2024 & 0.3176 & 0.3215 & 0.1739 & 0.5738 & 0.051 \\
    EigenScore~\cite{chen2024inside}
    & 2024 & 0.2771 & 0.2823 & 0.0870 & 0.5977 & 0.070 \\
    TraceDet~\cite{chang2025tracedet}
    & 2026 & 0.3695 & 0.3737 & 0.2174 & 0.5781 & 0.052 \\
    DynHD~\cite{qian2026dynhd}
    & 2026 & 0.3464 & 0.3523 & 0.1304 & 0.6109 & 0.075 \\
    TRE~\cite{weng2026tre}
    & 2026 & 0.2009 & 0.2052 & 0.0435 & 0.5809 & 0.065 \\
    \midrule
    \textbf{ReTrace} (ours)
    & 2026 & 0.7841 & \textbf{0.8031} & 0.0870
    & \textbf{0.8581} & \textbf{0.280} \\
    \bottomrule
  \end{tabular}%
}
\caption{Trajectory risk detection on the fixed SimpleQA validation
set using Dream. Error Recall is computed over default incorrect
outputs, whereas False Positive Rate is computed over default correct
outputs. All methods use only the training set for fitting, adaptation
or threshold calibration, and the validation set solely for final
evaluation.}
\label{tab:detection_simpleqa}
\end{table*}

We apply \emph{Bonferroni correction} to control the family-wise error rate at level \(\delta\). The certified policy set is:
\begin{equation}
\widehat{\Lambda}
=
\left\{
\lambda\in\Lambda:
p_{\lambda,\mathrm{miss}}
\leq
\frac{\delta}{2|\Lambda|}
\ \land\
p_{\lambda,\mathrm{harm}}
\leq
\frac{\delta}{2|\Lambda|}
\right\}.
\label{eq:certified_set}
\end{equation}

On the event in Corollary~1, any policy selected from \(\widehat{\Lambda}\) satisfies both risk limits. When \(\widehat{\Lambda}\) is non-empty, ReTrace selects the policy with the greatest calibration utility:
\begin{equation}
\lambda^{\star}
=
\operatorname*{arg\,max}_{\lambda\in\widehat{\Lambda}}
\widehat{U}(\lambda),
\label{eq:policy_selection}
\end{equation}
where \(\widehat{U}(\lambda)\) measures repair utility on the held-out calibration subset. The guarantee is taken over the calibration sample conditional on the fitting data. It is not a pointwise guarantee for every deployment input and assumes no distribution shift between calibration and deployment. The calibration sample counts for both risks, candidate family size, number of certified policies and selected-policy p-values are reported in the supplementary material.

The validation set remains untouched until the estimator, candidate policy family, risk limits and stopping rules have been fixed. The selected values of \(\alpha_{\mathrm{miss}}\), \(\alpha_{\mathrm{harm}}\) and \(\delta\), together with the selection of \(\gamma\), are reported in the experimental setup and supplementary material.

\section{Experiments}
\label{sec:experiments}

\subsection{Experimental Setup}
\label{sec:setup}

We evaluate ReTrace on frozen Dream v0 Instruct 7B~\cite{ye2025dream} and LLaDA 8B Instruct~\cite{nie2025llada} using SimpleQA~\cite{wei2024simpleqa}, TruthfulQA~\cite{lin2022truthfulqa} and PopQA~\cite{mallen2023trust}. Each dataset is split 80/20 into training/validation sets with a fixed seed. Training data are further split into disjoint fitting and calibration subsets for model-specific adaptation and LTT certification, respectively; validation is reserved for final evaluation. Unless stated otherwise, generation uses deterministic decoding with 64 denoising steps and at most 96 output tokens. Best-of-\(N\) instead uses independent stochastic runs with different seeds. Experiments use NVIDIA A100 and H200 GPUs.

For Dream, we use \(t_s=49\), risk baseline \(\gamma=0.75\) and repair step \(t_r=16\), one quarter into the 64-step process, consistent with evidence that correct answers can first emerge within this period~\cite{li2026knows}. Repair uses fresh denoising runs with cumulative position-specific token bans. Candidates are reassessed after each round; search stops upon acceptance, absence of new eligible events or budget exhaustion. LLaDA settings are selected separately to account for its different risk distribution and denoising dynamics. Its configuration and the full parameter search spaces are provided in the supplementary material.

For each backbone, risk limits are automatically selected on the fitting subset and fixed alongside the risk estimator and candidate policy family before LTT calibration. Dream uses \(\alpha_{\mathrm{miss}}=0.75\) and \(\alpha_{\mathrm{harm}}=0.15\). LTT certifies and selects policies on the held-out calibration subset at family-wise error level \(\delta=0.10\). All choices are fixed before validation. LLaDA's risk limits and configurations, dataset construction, parameter grids and implementation details are provided in the supplementary material.

\subsection{Quantitative Results}
\label{sec:quantitativeresults}

\begin{table*}[t]
\centering
\small
\begin{tabular}{l|c|ccccc}
\toprule
Method
& Year
& Recovered $\uparrow$
& Damaged $\downarrow$
& Net Gain $\uparrow$
& Final Correct $\uparrow$
& Final Accuracy $\uparrow$ \\
\midrule
Default~\cite{ye2025dream}
& 2025 & 0 & \textbf{0} & 0 & 23 & 0.0266 \\

ReMDM~\cite{wang2025remdm}
& 2025 & 1 & 17 & $-16$ & 7 & 0.0081 \\

T2M~\cite{yao2026t2m}
& 2026 & 4 & 4 & 0 & 23 & 0.0266 \\

CoRe~\cite{zhai2026core}
& 2026 & 3 & 2 & 1 & 24 & 0.0277 \\

PURE~\cite{park2026pure}
& 2026 & 5 & 7 & $-2$ & 21 & 0.0242 \\

OSCAR w/o Ret.~\cite{shah2026oscar}
& 2026 & 9 & 9 & 0 & 23 & 0.0266 \\
\midrule
\textbf{ReTrace} (ours)
& 2026
& \textbf{60}
& 2
& \textbf{58}
& \textbf{81}
& \textbf{0.0935} \\
\bottomrule
\end{tabular}
\caption{
Factual correction results on the SimpleQA validation set using Dream. Recovered and Damaged count default errors corrected and default correct outputs made incorrect, respectively. Baseline configurations are optimised on the training set and fixed before validation.
}
\label{tab:repair_simpleqa}
\end{table*}

\subsubsection{Detection Performance}

Tab.~\ref{tab:detection_simpleqa} compares methods for identifying risky default generations on Dream. LN Entropy is the most conservative method, producing no false positives but detecting only 9.73\% of default errors. Semantic Entropy increases error recall to 32.15\% by grouping semantically equivalent responses, although its false positive rate rises to 17.39\%. EigenScore uses the spectral structure of internal representations and achieves a stronger balance, with an error recall of 28.23\% and a false positive rate of 8.70\%. Among the dLLM-specific baselines, TraceDet obtains the highest error recall at 37.37\%, but its false positive rate of 21.74\% limits its balanced accuracy. DynHD provides the strongest baseline trade-off, reaching a balanced accuracy of 61.09\% and an MCC of 0.075. TRE is more conservative, with a false positive rate of 4.35\% and an error recall of 20.52\%. ReTrace raises error recall to 80.31\% while maintaining a false positive rate of 8.70\%, resulting in the highest balanced accuracy of 85.81\% and MCC of 0.280. Only 23 validation outputs are correct by default, making the false positive rate and MCC sensitive to individual mistakes. ReTrace nevertheless maintains a clear advantage, showing that persistent evidence across denoising states provides a more reliable risk signal than pointwise uncertainty, response-level consistency or generic trajectory features.

\subsubsection{Correction Performance}

Tab.~\ref{tab:repair_simpleqa} compares ReTrace with five inference-time repair or refinement baselines. ReMDM, T2M, CoRe and PURE are general dLLM refinement methods based on remasking or trajectory revision, while OSCAR targets hallucination localisation and correction. We adapt official implementations to Dream where available and otherwise follow the published method, changing only the model interface and mapping its schedule to 64 denoising steps. OSCAR is evaluated without retrieval to ensure equal information access. All backbones remain frozen, and configurations are selected on the training set and fixed before validation.

Default generation answers 23 of 866 questions correctly. Existing methods recover one to nine errors but damage two to 17 default correct outputs. CoRe is the only general refinement baseline with a positive net gain, adding one correct answer, while OSCAR recovers and damages nine. ReTrace recovers 60 errors and damages two, increasing the correct count from 23 to 81 and accuracy from 2.66\% to 9.35\%. This net gain of 58 demonstrates the effectiveness of risk-guided trajectory search for hallucination mitigation compared with general refinement methods.

\begin{figure}[t]
  \centering
  \begin{subfigure}[t]{0.48\linewidth}
    \centering
    \includegraphics[width=\linewidth]{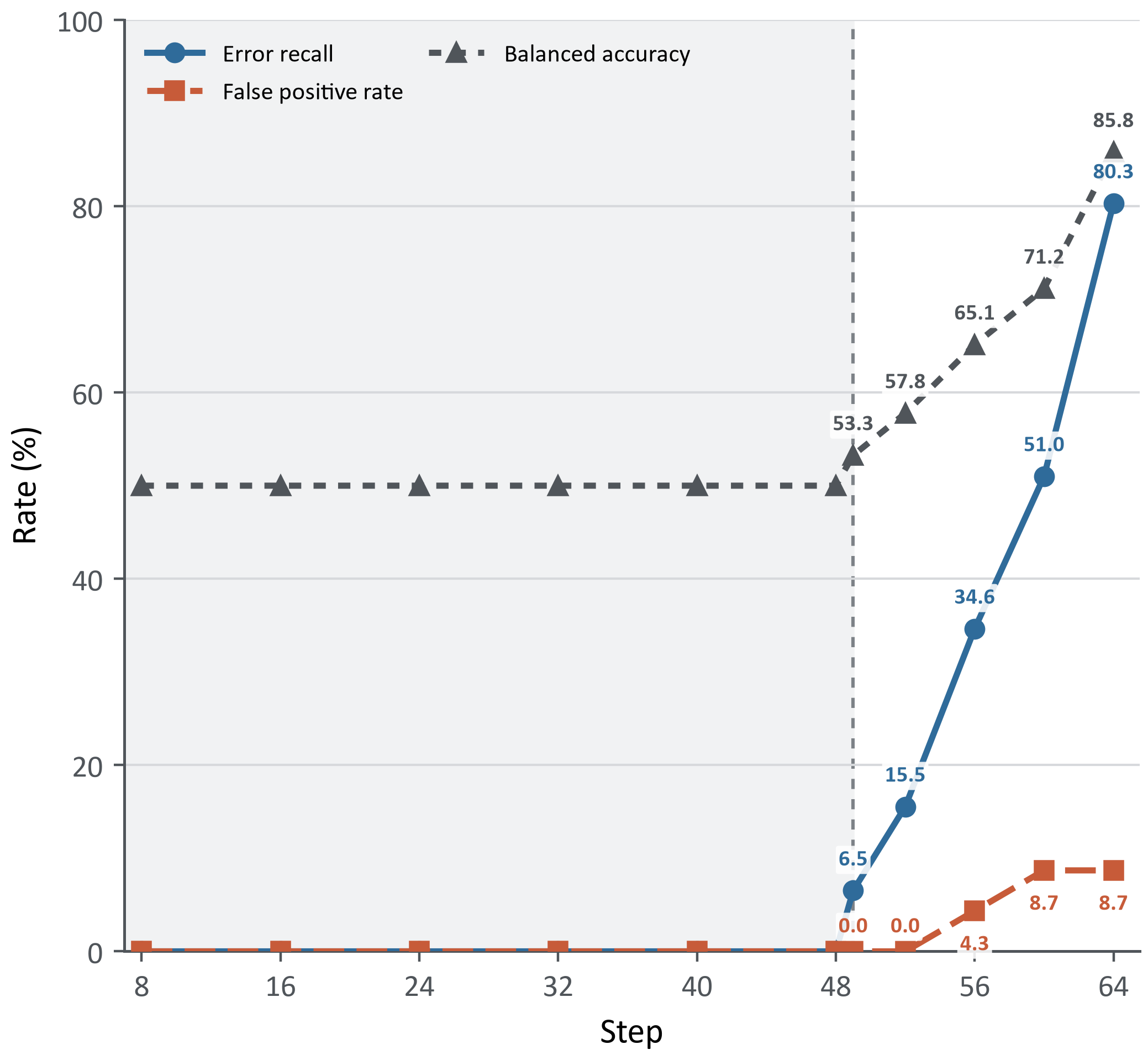}
    \caption{Detection performance by step.}
    \label{fig:detection_step}
  \end{subfigure}
  \hfill
  \begin{subfigure}[t]{0.48\linewidth}
    \centering
    \includegraphics[width=\linewidth]{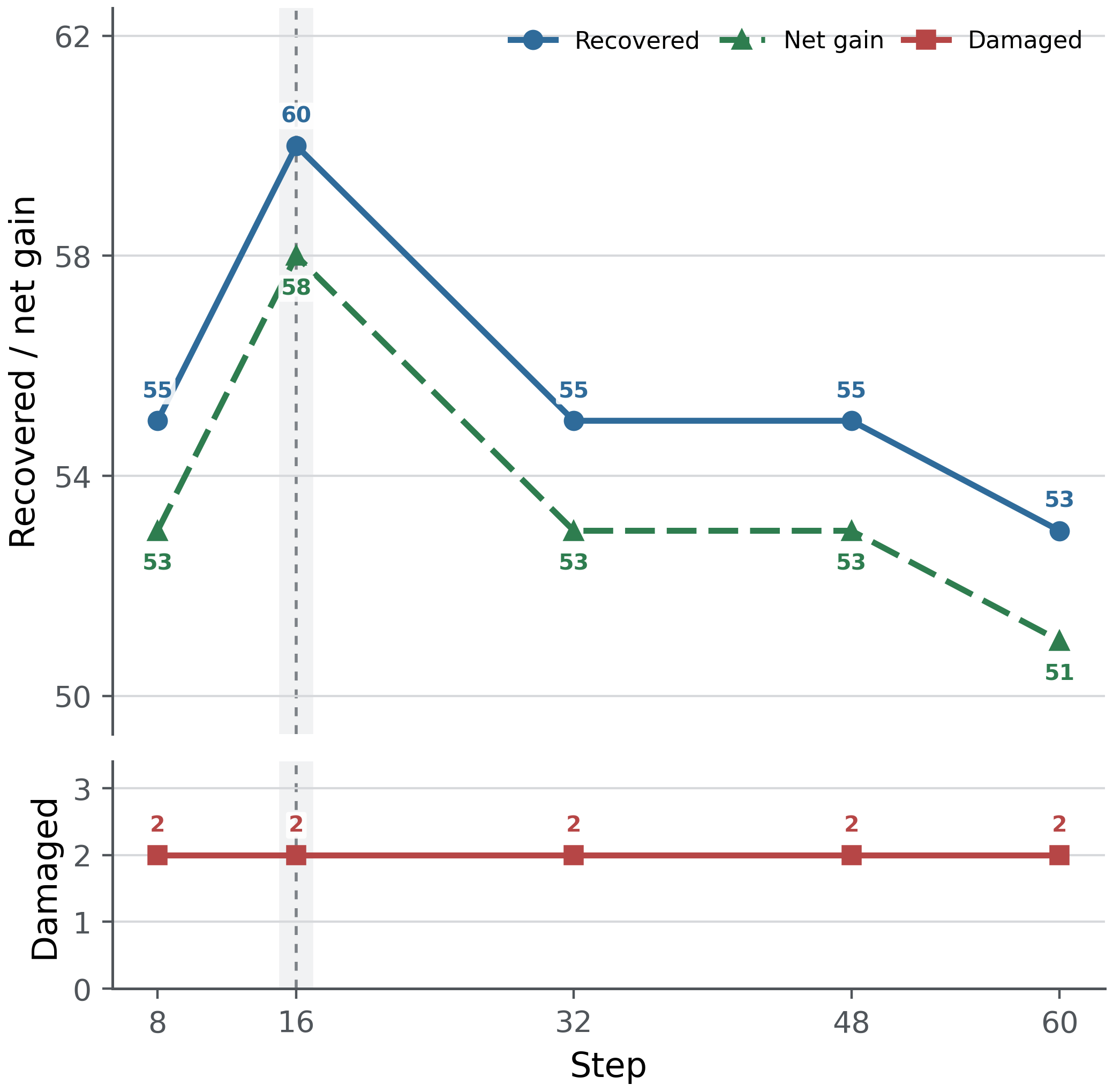}
    \caption{Repair performance by step.}
    \label{fig:repair_step}
  \end{subfigure}
  \caption{
  Effect of intervention timing. Detection becomes more reliable in later denoising steps, whereas repair is most effective when applied earlier.
  }
  \label{fig:step_analysis}
\end{figure}

\subsection{Temporal and Repair Strategy Analysis}

Fig.~\ref{fig:step_analysis} shows a temporal asymmetry between factual error detection and corrective intervention. Detection remains weak early, improves from step 49 and strengthens with additional late-stage information. Repair instead peaks at step 16, recovering 60 errors while damaging two correct responses for a net gain of 58, and becomes less effective later. Thus, late trajectories better identify risky default paths, while earlier states offer more scope to redirect generation, consistent with ReTrace's selected detection onset and repair step.

\begin{figure*}[t]
  \centering
  \includegraphics[width=0.90\linewidth]{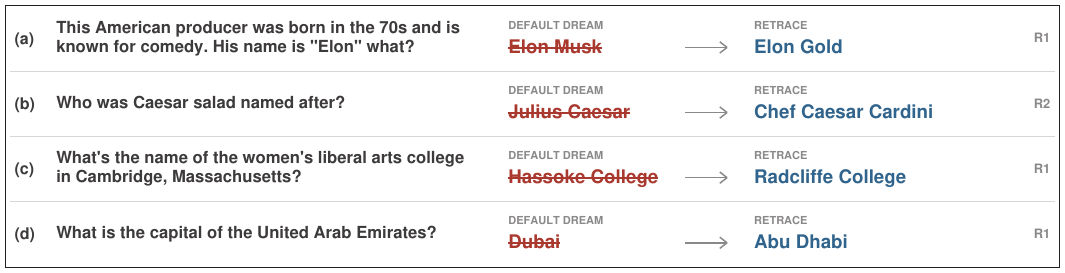}
  \caption{
  Examples of ReTrace repairs. Strikethrough marks Dream's default incorrect answer, bold blue text marks the corrected answer, and R1 and R2 denote the first and second repair rounds, respectively.
  }
  \label{fig:qualitative_repairs}
\end{figure*}

To test whether repeated decoding alone explains the gains, Best-of-3 and Best-of-5 use three and five independent stochastic denoising runs without remasking, token bans or cross-round feedback, selecting candidates with ReTrace's gold-free trajectory risk. They recover 23/26 default errors, damage 0/1 correct outputs and achieve 5.31\%/5.54\% accuracy, respectively, versus ReTrace's 60 recoveries, two damaged outputs and 9.35\% accuracy. Oracle inspection finds correct candidates for 58/73 samples under Best-of-3/5, but only 23/26 are selected; ReTrace generates correct candidates for 69 default errors and successfully repairs 60. Thus, repeated sampling can reach correct trajectories, but risk-based selection often fails to retain them. ReTrace instead directs search through intervention and reassesses each trajectory. Full Best-of-\(N\) results appear in the supplementary material.

\subsection{Applicability Across Models and Datasets}

Tab.~\ref{tab:generalisation_model} first evaluates the effectiveness of ReTrace across different backbone models on the same SimpleQA questions. For each backbone, the model-specific configuration is adapted using the fitting and held-out calibration subsets of the corresponding training split and fixed before validation. ReTrace raises Dream accuracy from 2.66\% to 9.35\% and LLaDA accuracy from 6.70\% to 9.01\%. The selected LLaDA configuration begins accumulating risk at step 47 rather than step 49 and uses \(\gamma=0\) rather than \(\gamma=0.75\), while retaining the same early repair step and cumulative hard-ban mechanism. Our trajectory statistics suggest that incorrect LLaDA paths are more stable and assign higher confidence to erroneous candidates, producing weaker uncertainty and risk signals. This pattern is consistent with the earlier observation window and lower risk baseline selected for LLaDA. Its smaller accuracy gain further suggests that these high-confidence errors are more difficult to redirect through local intervention.

\begin{table}[t]
\centering
\small
\begin{tabular}{ccc}
\toprule
Backbone
& Default Accuracy
& Final Accuracy \\
\midrule
Dream
& 0.0266 & 0.0935 \\
LLaDA
& 0.0670 & 0.0901 \\
\bottomrule
\end{tabular}
\caption{
Cross-backbone generalisation on SimpleQA. Configurations are adapted within the corresponding training split and fixed before validation.
}
\label{tab:generalisation_model}
\end{table}

\begin{table}[t]
\centering
\small
\begin{tabular}{ccc}
\toprule
Dataset
& Default Accuracy
& Final Accuracy \\
\midrule
SimpleQA
& 0.0266 & 0.0935 \\
TruthfulQA
& 0.1595 & 0.1963 \\
PopQA
& 0.1451 & 0.1598 \\
\bottomrule
\end{tabular}
\caption{
Cross-dataset generalisation using Dream. Configurations are adapted within the corresponding training split and fixed before validation.
}
\label{tab:generalisation_dataset}
\end{table}

We next hold the backbone fixed and vary the factual question answering benchmark. As shown in Tab.~\ref{tab:generalisation_dataset}, ReTrace consistently improves Dream across all three datasets. Accuracy increases from 2.66\% to 9.35\% on SimpleQA, from 15.95\% to 19.63\% on TruthfulQA and from 14.51\% to 15.98\% on PopQA. The configurations selected for Dream are nearly identical across datasets, whereas changing the backbone requires clear adjustments to the observation window and risk baseline. This contrast suggests that ReTrace is more sensitive to the denoising dynamics of the backbone than to the source benchmark. It is also consistent with trajectory-recoverable errors, for which another complete trajectory reaches the correct answer within the evaluated intervention space and computational budget. Repair effectiveness therefore depends primarily on generation dynamics, confidence in erroneous candidates and the reachability of alternative trajectories.

\subsection{Case Study}

Fig.~\ref{fig:qualitative_repairs} presents four representative repairs. In the first round, ReTrace corrects three plausible entity errors: Elon Musk to Elon Gold, Hassoke College to Radcliffe College, and Dubai to Abu Dhabi. The Caesar salad example shows why candidate trajectories must be reassessed after intervention. Dream initially attributes the dish to Julius Caesar. The first repair changes only ``named after'' to ``named for'' and leaves the incorrect entity unchanged. Because the resulting trajectory remains above the acceptance threshold, ReTrace performs a second intervention and attributes the dish correctly to chef Caesar Cardini. These examples show that local intervention can recover factual answers missed by the default trajectory, while reassessment allows search to continue within the available intervention budget when an initial repair changes the wording without resolving the underlying error.

\section{Conclusion}

This work formulates hallucination mitigation in dLLMs as a selective trajectory search problem, motivated by the observation that an incorrect default answer may still be recoverable along an alternative denoising trajectory. Building on the temporal asymmetry between error detection and corrective intervention, we introduce ReTrace, which uses persistent late risk to guide early intervention in subsequent denoising runs and reassesses candidates without gold answers. LTT selects search policies under limits on detection misses among trajectory-recoverable errors and harm to default-correct outputs. Across dLLM backbones and factual QA benchmarks, ReTrace improves accuracy without updating backbone parameters or accessing external knowledge at inference time. \textbf{Limitations and Future Work.} ReTrace can only recover errors for which correct trajectories can be found within the explored search space. Nevertheless, formulating hallucination mitigation as a trajectory search problem provides a different perspective on how the existing capabilities of diffusion language models can be more reliably exploited. Future work could explore broader intervention spaces, more efficient search strategies, and more reliable criteria for trajectory selection.

\section*{Acknowledgments}
This work was partially supported by the EU projects euroFMX (GA 101299128) and CEREBRA-AI (GA 101299046), and also received support from the UKRI Turing AI Fellowship (EP/W002981/1) and Microsoft Ltd.

\bibliographystyle{unsrtnat}
\bibliography{references}

@inproceedings{nie2025llada,
  title     = {Large Language Diffusion Models},
  author    = {Nie, Shen and Zhu, Fengqi and You, Zebin and Zhang, Xiaolu
               and Ou, Jingyang and Hu, Jun and Zhou, Jun and Lin, Yankai
               and Wen, Ji-Rong and Li, Chongxuan},
  booktitle = {Advances in Neural Information Processing Systems},
  volume    = {38},
  pages     = {50608--50646},
  publisher = {Curran Associates, Inc.},
  year      = {2025},
  url       = {https://proceedings.neurips.cc/paper_files/paper/2025/file/48b383b24230e0e6e649d9c98dae4d8c-Paper-Conference.pdf}
}

@article{ye2025dream,
  title         = {Dream 7B: Diffusion Large Language Models},
  author        = {Ye, Jiacheng and Xie, Zhihui and Zheng, Lin and Gao, Jiahui
                   and Wu, Zirui and Jiang, Xin and Li, Zhenguo and Kong, Lingpeng},
  journal       = {arXiv preprint arXiv:2508.15487},
  year          = {2025},
  eprint        = {2508.15487},
  archivePrefix = {arXiv},
  primaryClass  = {cs.CL},
  url           = {https://arxiv.org/abs/2508.15487}
}

@inproceedings{guo2026lost,
  title     = {Lost in Diffusion: Uncovering Hallucination Patterns and
               Failure Modes in Diffusion Large Language Models},
  author    = {Guo, Zhengnan and Tan, Fei},
  booktitle = {Findings of the Association for Computational Linguistics:
               ACL 2026},
  pages     = {17805--17818},
  publisher = {Association for Computational Linguistics},
  year      = {2026},
  doi       = {10.18653/v1/2026.findings-acl.882},
  url       = {https://aclanthology.org/2026.findings-acl.882/}
}

@inproceedings{chang2025tracedet,
  title     = {{TraceDet}: Hallucination Detection from the Decoding Trace
               of Diffusion Large Language Models},
  author    = {Chang, Shenxu and Yu, Junchi and Wang, Weixing and
               Chen, Yongqiang and Yu, Jialin and Torr, Philip and Gu, Jindong},
  booktitle = {The Fourteenth International Conference on Learning Representations},
  year      = {2026},
  url       = {https://openreview.net/forum?id=4puxTouUSV}
}

@article{qian2026dynhd,
  title         = {{DynHD}: Hallucination Detection for Diffusion Large Language
                   Models via Denoising Dynamics Deviation Learning},
  author        = {Qian, Yanyu and Tan, Yue and Liu, Yixin and Yu, Wang and Pan, Shirui},
  journal       = {arXiv preprint arXiv:2603.16459},
  year          = {2026},
  eprint        = {2603.16459},
  archivePrefix = {arXiv},
  primaryClass  = {cs.CL},
  url           = {https://arxiv.org/abs/2603.16459}
}

@article{zhao2026hive,
  title         = {{HIVE}: Hidden-Evidence Verification for Hallucination
                   Detection in Diffusion Large Language Models},
  author        = {Zhao, Guoshenghui and Zhao, Weijie and Yu, Tan},
  journal       = {arXiv preprint arXiv:2604.26139},
  year          = {2026},
  eprint        = {2604.26139},
  archivePrefix = {arXiv},
  primaryClass  = {cs.CL},
  url           = {https://arxiv.org/abs/2604.26139}
}

@inproceedings{huang2025remedi,
  title     = {Don't Settle Too Early: Self-Reflective Remasking for
               Diffusion Language Models},
  author    = {Huang, Zemin and Wang, Yuhang and Chen, Zhiyang and
               Qi, Guo-Jun},
  booktitle = {The Fourteenth International Conference on Learning
               Representations},
  year      = {2026},
  url       = {https://openreview.net/forum?id=BsZeTuB5fD}
}

@inproceedings{ren2026medlm,
  title     = {Edit-Based Refinement for Parallel Masked Diffusion
               Language Models},
  author    = {Ren, Houxing and Zhan, Mingjie and Lu, Zimu and Wang, Ke and
               Yang, Yunqiao and Hou, Haotian and Pan, Junting and
               Li, Hongsheng},
  booktitle = {Proceedings of the 43rd International Conference on
               Machine Learning},
  series    = {Proceedings of Machine Learning Research},
  volume    = {306},
  year      = {2026},
  url       = {https://openreview.net/forum?id=a1UcGYKhJU}
}

@article{shen2026ordertoken,
  title         = {Improving Diffusion Language Model Decoding through
                   Joint Search in Generation Order and Token Space},
  author        = {Shen, Yangyi and Feng, Tianjian and Han, Jiaqi and
                   Wang, Wen and Chen, Tianlang and Shen, Chunhua and
                   Leskovec, Jure and Ermon, Stefano},
  journal       = {arXiv preprint arXiv:2601.20339},
  year          = {2026},
  eprint        = {2601.20339},
  archivePrefix = {arXiv},
  primaryClass  = {cs.LG},
  url           = {https://arxiv.org/abs/2601.20339}
}

@inproceedings{suresh2025dingo,
  title     = {{DINGO}: Constrained Inference for Diffusion {LLM}s},
  author    = {Suresh, Tarun and Banerjee, Debangshu and Ugare, Shubham and
               Misailovic, Sasa and Singh, Gagandeep},
  booktitle = {Advances in Neural Information Processing Systems},
  volume    = {38},
  year      = {2025},
  url       = {https://proceedings.neurips.cc/paper_files/paper/2025/hash/eb17a2030d1bd4a1bd29531bcd626705-Abstract-Conference.html}
}

@inproceedings{austin2021structured,
  title={Structured Denoising Diffusion Models in Discrete State-Spaces},
  author={Austin, Jacob and Johnson, Daniel D. and Ho, Jonathan and Tarlow, Daniel and {van den Berg}, Rianne},
  booktitle={Advances in Neural Information Processing Systems},
  volume={34}, pages={17981--17993}, year={2021},
  url={https://proceedings.neurips.cc/paper/2021/hash/958c530554f78bcd8e97125b70e6973d-Abstract.html}
}

@inproceedings{lou2024sedd,
  title={Discrete Diffusion Modeling by Estimating the Ratios of the Data Distribution},
  author={Lou, Aaron and Meng, Chenlin and Ermon, Stefano},
  booktitle={Proceedings of the 41st International Conference on Machine Learning},
  series={Proceedings of Machine Learning Research}, volume={235},
  pages={32819--32848}, year={2024},
  url={https://proceedings.mlr.press/v235/lou24a.html}
}

@inproceedings{sahoo2024mdlm,
  title={Simple and Effective Masked Diffusion Language Models},
  author={Sahoo, Subham Sekhar and Arriola, Marianne and Schiff, Yair and Gokaslan, Aaron and Marroquin, Edgar and Chiu, Justin T. and Rush, Alexander and Kuleshov, Volodymyr},
  booktitle={Advances in Neural Information Processing Systems},
  volume={37}, year={2024},
  doi={10.52202/079017-4135},
  url={https://proceedings.neurips.cc/paper_files/paper/2024/hash/eb0b13cc515724ab8015bc978fdde0ad-Abstract-Conference.html}
}

@article{farquhar2024semantic,
  title={Detecting Hallucinations in Large Language Models Using Semantic Entropy},
  author={Farquhar, Sebastian and Kossen, Jannik and Kuhn, Lorenz and Gal, Yarin},
  journal={Nature}, volume={630}, pages={625--630}, year={2024},
  doi={10.1038/s41586-024-07421-0},
  url={https://www.nature.com/articles/s41586-024-07421-0}
}

@inproceedings{azaria2023internal,
  title={The Internal State of an {LLM} Knows When It Is Lying},
  author={Azaria, Amos and Mitchell, Tom},
  booktitle={Findings of the Association for Computational Linguistics: EMNLP 2023},
  pages={967--976}, publisher={Association for Computational Linguistics},
  year={2023}, doi={10.18653/v1/2023.findings-emnlp.68},
  url={https://aclanthology.org/2023.findings-emnlp.68/}
}

@article{sun2026tracelock,
  title={The Path Matters: Learning a Token-Commitment Policy for Diffusion Language Models},
  author={Sun, Bohang and Zhu, Max and Caso, Francesco and Gu, Jindong and Yu, Junchi and Torr, Philip and Li{\`o}, Pietro and Yu, Jialin},
  journal={arXiv preprint arXiv:2605.24697}, year={2026},
  eprint={2605.24697}, archivePrefix={arXiv}, primaryClass={cs.CL},
  url={https://arxiv.org/abs/2605.24697}
}

@article{yeh2026ralc,
  title={Retrieval-Augmented Linguistic Calibration},
  author={Yeh, Yi-Fan and Tao, Linwei and Dong, Minjing and Huang, Tao and Yu, Jialin and Torr, Philip and Xu, Chang},
  journal={arXiv preprint arXiv:2605.19344}, year={2026},
  eprint={2605.19344}, archivePrefix={arXiv}, primaryClass={cs.CL},
  url={https://arxiv.org/abs/2605.19344}
}

@inproceedings{li2023iti,
  title={Inference-Time Intervention: Eliciting Truthful Answers from a Language Model},
  author={Li, Kenneth and Patel, Oam and Vi{\'e}gas, Fernanda and Pfister, Hanspeter and Wattenberg, Martin},
  booktitle={Advances in Neural Information Processing Systems},
  volume={36}, year={2023},
  url={https://proceedings.neurips.cc/paper_files/paper/2023/hash/81b8390039b7302c909cb769f8b6cd93-Abstract-Conference.html}
}

@inproceedings{chuang2024dola,
  title={{DoLa}: Decoding by Contrasting Layers Improves Factuality in Large Language Models},
  author={Chuang, Yung-Sung and Xie, Yujia and Luo, Hongyin and Kim, Yoon and Glass, James R. and He, Pengcheng},
  booktitle={The Twelfth International Conference on Learning Representations},
  year={2024},
  url={https://proceedings.iclr.cc/paper_files/paper/2024/hash/edc36117f795ca52a0cbf6a7b3882859-Abstract-Conference.html}
}

@article{angelopoulos2021ltt,
  title={Learn then Test: Calibrating Predictive Algorithms to Achieve Risk Control},
  author={Angelopoulos, Anastasios N. and Bates, Stephen and Cand{\`e}s, Emmanuel J. and Jordan, Michael I. and Lei, Lihua},
  journal={arXiv preprint arXiv:2110.01052}, year={2021},
  eprint={2110.01052}, archivePrefix={arXiv}, primaryClass={cs.LG},
  url={https://arxiv.org/abs/2110.01052}
}

@article{wei2024simpleqa,
  title   = {Measuring Short-Form Factuality in Large Language Models},
  author  = {Wei, Jason and Nguyen, Karina and Chung, Hyung Won and
             Jiao, Yunxin Joy and Papay, Spencer and Glaese, Amelia and
             Schulman, John and Fedus, William},
  journal = {arXiv preprint arXiv:2411.04368},
  year    = {2024},
  url     = {https://arxiv.org/abs/2411.04368}
}

@inproceedings{lin2022truthfulqa,
  title     = {{TruthfulQA}: Measuring How Models Mimic Human Falsehoods},
  author    = {Lin, Stephanie and Hilton, Jacob and Evans, Owain},
  booktitle = {Proceedings of the 60th Annual Meeting of the
               Association for Computational Linguistics
               (Volume 1: Long Papers)},
  pages     = {3214--3252},
  address   = {Dublin, Ireland},
  publisher = {Association for Computational Linguistics},
  year      = {2022},
  doi       = {10.18653/v1/2022.acl-long.229},
  url       = {https://aclanthology.org/2022.acl-long.229/}
}

@inproceedings{mallen2023trust,
  title     = {When Not to Trust Language Models: Investigating Effectiveness of Parametric and Non-Parametric Memories},
  author    = {Mallen, Alex and Asai, Akari and Zhong, Victor and Das, Rajarshi and Khashabi, Daniel and Hajishirzi, Hannaneh},
  booktitle = {Proceedings of the 61st Annual Meeting of the Association for Computational Linguistics (Volume 1: Long Papers)},
  pages     = {9802--9822},
  year      = {2023},
  address   = {Toronto, Canada},
  publisher = {Association for Computational Linguistics},
  doi       = {10.18653/v1/2023.acl-long.546},
  url       = {https://aclanthology.org/2023.acl-long.546/}
}

@inproceedings{chen2024inside,
  title = {{INSIDE}: {LLM}s' Internal States Retain the Power of Hallucination Detection},
  author = {Chen, Chao and Liu, Kai and Chen, Ze and Gu, Yi and Wu, Yue and Tao, Mingyuan and Fu, Zhihang and Ye, Jieping},
  booktitle = {The Twelfth International Conference on Learning Representations},
  year = {2024},
  url = {https://openreview.net/forum?id=Zj12nzlQbz}
}

@misc{weng2026tre,
  title = {{TRE}: Training-Free Hallucination Detection for Diffusion Language Models},
  author = {Weng, Pengcheng and Qian, Yanyu and Tan, Yue and Liu, Yixin},
  year = {2026},
  doi = {10.20944/preprints202606.2166.v1},
  url = {https://www.preprints.org/manuscript/202606.2166}
}

@inproceedings{wang2025remdm,
  title     = {Remasking Discrete Diffusion Models with Inference-Time Scaling},
  author    = {Wang, Guanghan and Schiff, Yair and Sahoo, Subham Sekhar and Kuleshov, Volodymyr},
  booktitle = {Advances in Neural Information Processing Systems},
  year      = {2025},
  url       = {https://arxiv.org/abs/2503.00307}
}

@misc{yao2026t2m,
  title         = {Remask, Don't Replace: Token-to-Mask Refinement in Diffusion Large Language Models},
  author        = {Yao, Lin},
  year          = {2026},
  eprint        = {2604.18738},
  archivePrefix = {arXiv},
  primaryClass  = {cs.CL},
  url           = {https://arxiv.org/abs/2604.18738}
}

@misc{zhai2026core,
  title         = {{CORE}: Context-Robust Remasking for Diffusion Language Models},
  author        = {Zhai, Kevin and Mollah, Sabbir and Wang, Zhenyi and Shah, Mubarak},
  year          = {2026},
  eprint        = {2602.04096},
  archivePrefix = {arXiv},
  primaryClass  = {cs.LG},
  url           = {https://arxiv.org/abs/2602.04096}
}

@inproceedings{park2026pure,
  title     = {{PURE}: Post-hoc Unlocking and REfinement for Discrete Diffusion Decoding},
  author    = {Park, Yangryeol and Lee, Kunhui and Choi, Hanback and Park, Cheoneum and Jeon, Donghyeon and Kang, Inho and Na, Seung-Hoon},
  booktitle = {Findings of the Association for Computational Linguistics: ACL 2026},
  pages     = {24653--24667},
  year      = {2026},
  publisher = {Association for Computational Linguistics},
  doi       = {10.18653/v1/2026.findings-acl.1234},
  url       = {https://aclanthology.org/2026.findings-acl.1234/}
}

@misc{shah2026oscar,
  title         = {{OSCAR}: Orchestrated Self-verification and Cross-path Refinement},
  author        = {Shah, Yash and Chakraborty, Abhijit and Devulapally, Naresh Kumar and Lokhande, Vishnu and Gupta, Vivek},
  year          = {2026},
  eprint        = {2604.01624},
  archivePrefix = {arXiv},
  primaryClass  = {cs.AI},
  url           = {https://arxiv.org/abs/2604.01624}
}

@inproceedings{li2026knows,
  title     = {Diffusion Language Model Knows the Answer Before It Decodes},
  author    = {Pengxiang Li and Yefan Zhou and Dilxat Muhtar and Lu Yin and Shilin Yan and Li Shen and Yi Liang and Soroush Vosoughi and Shiwei Liu},
  booktitle = {The Fourteenth International Conference on Learning Representations},
  year      = {2026},
  url       = {https://openreview.net/forum?id=g88nt4ieTG}
}

@inproceedings{song2026when,
  title     = {When Diffusion Language Models Hesitate: Detecting and Correcting Visual Hallucinations via Confidence Fluctuation},
  author    = {Song, Wenzheng and Chen, Pei and Tan, Yichen and Li, Zejian and Sun, Lingyun},
  booktitle = {Proceedings of the 43rd International Conference on Machine Learning},
  year      = {2026},
  volume    = {306},
  series    = {Proceedings of Machine Learning Research},
  pages     = {114523--114544},
  publisher = {PMLR},
  url       = {https://proceedings.mlr.press/v306/song26d.html}
}

@inproceedings{yao2026follow,
  title     = {Follow the Latent Roadmap: Navigating Revocable Decoding for Diffusion {LLM}s with Anchor Tokens},
  author    = {Yao, Yizhen and Zhu, Qinglin and Zhao, Runcong and Dai, Xiangxiang and Xiang, Yanzheng and He, Yulan and Gui, Lin},
  booktitle = {Proceedings of the 2026 Conference on Empirical Methods in Natural Language Processing},
  year      = {2026},
  month     = oct,
  address   = {Budapest, Hungary},
  pages     = {28615--28634},
  publisher = {Association for Computational Linguistics},
  url       = {https://aclanthology.org/2026.emnlp-main.1256/}
}

@inproceedings{bai2026prism,
  title     = {{PRISM}: Efficient Test-Time Scaling via Hierarchical Search and Self-Verification for Discrete Diffusion Language Models},
  author    = {Bai, Jinbin and Li, Yixuan and Zhu, Yuchen and Xin, Yi and Shi, Qingyu and Feng, Aosong and Liu, Xiaohong and Tao, Molei and Xue, Jianru and Li, Xiangtai and Yang, Ming-Hsuan},
  booktitle = {Proceedings of the 43rd International Conference on Machine Learning},
  year      = {2026},
  volume    = {306},
  series    = {Proceedings of Machine Learning Research},
  pages     = {5348--5388},
  publisher = {PMLR},
  url       = {https://proceedings.mlr.press/v306/bai26f.html}
}

\clearpage

\section*{Supplementary Material}

\subsection*{Models}

We evaluate ReTrace on two diffusion language models: Dream v0 Instruct 7B and LLaDA 8B Instruct. Dream generates responses by iteratively recovering masked positions, which allows us to observe when factual content emerges, changes and stabilises during denoising. LLaDA follows a related masked diffusion process but exhibits different risk distributions and denoising dynamics. Evaluating both backbones tests whether ReTrace transfers across models with different trajectory characteristics. Both backbone models remain frozen throughout all experiments.

\subsection*{Datasets}

We use three factual question answering datasets: SimpleQA, TruthfulQA and PopQA. SimpleQA contains short fact seeking questions with objectively verifiable answers. TruthfulQA includes questions that commonly elicit misconceptions or imitative falsehoods, providing a setting in which plausible generation can lead to factually incorrect answers. PopQA consists of open domain entity relation questions with an emphasis on less popular, long tail knowledge. Together, these datasets cover direct factual recall, common misconceptions and less frequent factual entities.

\subsection*{Data Splits}

The three datasets do not provide a common training and validation structure suitable for trajectory risk estimation, policy certification and independent evaluation. We therefore divide each dataset into an 80\% training set and a 20\% validation set using a fixed random seed. The training set is further divided into a fitting subset and a disjoint held-out calibration subset. We use the fitting subset to train the risk estimator, adapt model-specific parameters, determine the finite candidate policy family and select the risk limits. The held-out calibration subset is reserved for Learn Then Test (LTT) certification. The validation set is accessed only after these choices have been fixed and is used solely for final detection and repair evaluation. We deduplicate examples at the question level so that identical or repeated questions cannot appear in different partitions.

\subsection*{Implementation Details}

Unless otherwise stated, generation uses 64 denoising steps and a maximum response length of 96 tokens. Default decoding and ReTrace use deterministic generation. Stochastic decoding is enabled only for sampling baselines such as Best-of-\(N\). All methods use the same question format, response length and frozen backbone model. ReTrace changes only the inference trajectory and does not update model parameters. Experiments are conducted on NVIDIA A100 and H200 GPUs.

\paragraph{Trajectory risk estimator.}
For Dream/SimpleQA, the risk estimator uses 294 numerical features
computed from the denoising states observed up to the current step.
These comprise 13 prefix-level counts and ratios, 153 statistics
over token histories, 124 features from the current and previous
steps, and four indicators for the quarters of the denoising run.

The prefix-level features record the cutoff step and its fraction
of the full run, the numbers of observed steps, distinct positions,
and position observations, the unmasked fraction, and counts or
rates of revisions, newly filled positions, and disagreements
between the current token and the top-ranked prediction. The
history features summarise confidence margins, top-\(k\) entropy,
top-ranked logits and probabilities, their changes between
successive observations, token and prediction switches, and the
timing and duration of token stability. Each summary uses the mean,
standard deviation, minimum, maximum, and the 10th, 50th, 90th, 95th,
and 99th percentiles. For each of the current and previous steps,
we record eight position and event counts or densities and apply
the same nine statistics to margins, entropy, logits, and
probabilities across all positions, and to margins and entropy
across revised or newly filled positions.

Each training prefix inherits the label of its default final
answer, with incorrect answers as the positive class. We impute
missing values using training medians, standardise each feature
using training statistics, and fit a class-balanced logistic
regression model with \(L_2\) regularisation. At inference time,
the fitted model estimates the probability of default-answer
incorrectness from the observed prefix.

We select configurations separately for each backbone. For Dream, ReTrace begins accumulating trajectory risk at \(t_s=49\), uses a risk baseline of \(\gamma=0.75\), and applies local repair at \(t_r=16\). The selected risk limits are \(\alpha_{\mathrm{miss}}=0.75\) and \(\alpha_{\mathrm{harm}}=0.15\). For LLaDA, risk accumulation begins at \(t_s=47\), the risk baseline is \(\gamma=0\), and the repair step remains \(t_r=16\). For LLaDA, the miss and harm risk limits are
\(\alpha_{\mathrm{miss}}=0.80\) and \(\alpha_{\mathrm{harm}}=0.10\),
respectively.

Each repair attempt starts a new denoising run from the original prompt. Cumulative position-specific hard bans remain active throughout the run, and selected positions are remasked when the run reaches \(t_r\). The completed candidate is then reassessed without a gold answer. Search stops when a candidate satisfies its calibrated acceptance threshold, no new eligible event is found, or the repair budget is exhausted. LTT certification uses a family-wise error level of \(\delta=0.10\). All model-specific risk limits, thresholds and stopping rules are fixed before validation.

\subsection*{Evaluation Protocol}

\begin{table*}[t]
\centering
\small
\begin{tabular}{l|cccccc}
\toprule
Method
& Recovered $\uparrow$
& Damaged $\downarrow$
& Net Gain $\uparrow$
& Oracle Recovered
& Final Correct $\uparrow$
& Final Accuracy $\uparrow$ \\
\midrule
Default
& 0
& \textbf{0}
& 0
& --
& 23
& 0.0266 \\

Best-of-3
& 23
& \textbf{0}
& 23
& 58
& 46
& 0.0531 \\

Best-of-5
& 26
& 1
& 25
& \textbf{73}
& 48
& 0.0554 \\
\midrule
\textbf{ReTrace}
& \textbf{60}
& 2
& \textbf{58}
& 69
& \textbf{81}
& \textbf{0.0935} \\
\bottomrule
\end{tabular}
\caption{
Best-of-\(N\) analysis on the fixed SimpleQA validation set using Dream. Oracle Recovered counts examples for which at least one sampled candidate is correct. Final results use gold-free trajectory risk rather than reference answers for candidate selection.
}
\label{tab:bestofn_analysis}
\end{table*}

\begin{table*}[t]
\centering
\small
\begin{tabular}{l|ccccc}
\toprule
Method
& Risk Rate
& Error Recall $\uparrow$
& False Positive Rate $\downarrow$
& Balanced Accuracy $\uparrow$
& MCC $\uparrow$ \\
\midrule
Step Threshold
& 0.2425
& 0.2456
& 0.1304
& 0.5576
& 0.0432 \\

Logistic Regression
& 0.2575
& 0.2633
& \textbf{0.0435}
& 0.6099
& 0.0808 \\

Random Forest
& 0.9954
& \textbf{0.9964}
& 0.9565
& 0.5200
& 0.0947 \\

Trace Transformer
& 0.8048
& 0.8055
& 0.7826
& 0.5114
& 0.0093 \\

Contrastive Transformer
& 0.7367
& 0.7367
& 0.7391
& 0.4988
& $-0.0009$ \\
\midrule
\textbf{ReTrace}
& 0.7841
& 0.8031
& 0.0870
& \textbf{0.8581}
& \textbf{0.280} \\
\bottomrule
\end{tabular}
\caption{
Default error detection on the fixed SimpleQA validation set using Dream. All models, thresholds and policy choices use only the training split and are fixed before validation.
}
\label{tab:detection_model_comparison}
\end{table*}

We apply the same answer evaluation protocol to all methods. Generated answers are normalised for capitalisation, surrounding whitespace and punctuation. Dataset-provided aliases are accepted where available. Multi-token answers must express the complete reference answer, and partial token matches are not counted as correct. Semantically equivalent complete formulations are accepted during manual verification.

For default error detection, Risk Rate is the proportion of responses classified as high risk. Error Recall is the proportion of default incorrect responses identified as high risk. False Positive Rate is the proportion of default correct responses incorrectly flagged. We also report Balanced Accuracy and the Matthews correlation coefficient (MCC) because the validation set is strongly imbalanced.

For repair evaluation, Recovered counts default incorrect responses that become correct after intervention. Damaged counts default correct responses that become incorrect. Net Gain is Recovered minus Damaged. Final Correct is the total number of correct responses after intervention, and Final Accuracy is calculated over the complete validation set rather than only the high risk subset.

For sampling analyses, Oracle Recovered counts examples for which at least one generated candidate is correct. This oracle measure estimates candidate generation potential and is not used for candidate selection. Reported Best-of-\(N\) results select candidates using only the gold-free trajectory risk score.

\subsection*{Best-of-\texorpdfstring{\(N\)}{N} Analysis}

We compare ReTrace with Best-of-3 and Best-of-5 to test whether its improvement can be explained by additional generation attempts. The two baselines perform three and five independent stochastic denoising runs, respectively, without remasking, token bans or feedback between runs. They select the final candidate using the same gold-free trajectory risk criterion used by ReTrace. Responses not selected for intervention retain their default answers.

As shown in Tab.~\ref{tab:bestofn_analysis}, Best-of-3 and Best-of-5 generate at least one correct candidate for 58 and 73 examples, respectively, but automatically select a correct answer for only 23 and 26. Best-of-5 therefore reaches a final accuracy of 5.54\% despite using five independent runs, compared with 9.35\% for ReTrace. Additional sampling can expose correct trajectories, but independent runs do not use previous failures to direct subsequent generation. ReTrace instead uses persistent trajectory risk and local token events to constrain each new run, then reassesses the resulting candidate before deciding whether to continue.

\subsection*{Exploratory Study of Default Error Detection}

Our initial experiments treated default error detection as a supervised trajectory classification problem. We compare detectors of different complexity: Step Threshold, Logistic Regression, Random Forest, Trace Transformer and Contrastive Transformer. Each detector is fitted and calibrated using only the training split, while the fixed validation split is reserved for final evaluation.

As shown in Tab.~\ref{tab:detection_model_comparison}, Step Threshold and Logistic Regression are conservative. Logistic Regression has a false positive rate of 4.35\% but detects only 26.33\% of default incorrect responses. Random Forest reaches 99.64\% error recall but incorrectly flags 95.65\% of default correct responses, indicating that it classifies almost every response as high risk. Trace Transformer and Contrastive Transformer detect 80.55\% and 73.67\% of default errors, respectively, but their false positive rates reach 78.26\% and 73.91\%. Under this highly imbalanced distribution, the learned trajectory classifiers tend to overpredict the majority class.

ReTrace obtains 80.31\% error recall with a false positive rate of 8.70\%. At a recall comparable to Trace Transformer, it reduces the false positive rate from 78.26\% to 8.70\% and achieves the highest Balanced Accuracy of 0.8581 and MCC of 0.280. These results support the use of persistent risk accumulated over later denoising states rather than direct end-to-end trajectory classification.

\subsection*{Recoverability Protocol}

We construct recoverability labels using completed alternative
trajectories from the same frozen model. Each generation starts from
the original prompt and uses 64 denoising steps with up to 96 output
tokens. Intervention positions are selected using trajectory risk and
local token events.

\paragraph{Local event scoring.}
For Dream/SimpleQA, we consider unmasked content tokens at steps
49--64 or within three steps of either the first risk threshold
crossing or the peak risk step, when available. A token is a candidate
event if it is newly filled, changes, or differs from the top-ranked
token prediction. We score each candidate at step \(t\) as follows:
\begin{align*}
S ={}& 3I_{\mathrm{fill}} + 2I_{\mathrm{change}}
       + 1.5I_{\mathrm{mismatch}} \\
    &+ I_{t\geq49} + 0.8I_{\mathrm{ans}} \\
    &+ 0.25\min(H,3) + 0.25[3-m]_+ \\
    &+ 0.5[0.9-p_1]_+
       + \sum_{c\in C}[1.2-0.2|t-c|]_+ .
\end{align*}
The \(I\) terms are indicators. Here \(H\) is the top-\(k\) token
entropy, \(m\) is the confidence margin, \(p_1\) is the probability
of the top-ranked token, and \([x]_+ = \max(0,x)\). The list \(C\)
contains the first risk threshold crossing and the peak risk step,
with one entry for each when available. After stripping leading and
trailing non-alphanumeric characters, a token is answer-like if it
contains a digit, has at least five characters, is title case, or
is uppercase.

We rank candidates by descending score, breaking ties by earlier
step and then lower token position. If there are no candidate events,
we score answer-like tokens from the latest state containing any
eligible ones and subtract one point from each fallback score.

Position-specific token bans are accumulated across generation
rounds, and selected positions are remasked at the designated repair
step. Gold references are used to evaluate completed answers, not to
construct candidates.

A default error is labelled recoverable if at least one completed
candidate is correct. Otherwise, it is labelled unrecovered under the
specified search protocol. Cases without eligible intervention
positions are recorded separately.

For validation, the repair step is 16 and the two candidate
configurations use cumulative ban depths of one and two. Existing
candidate records are retained, and missing records are regenerated
using the original sample identifiers. Recoverability is determined
from all completed candidates, regardless of whether the final
acceptance rule selects them.

For calibration, we use 865 saved sample identifiers and a fixed grid
of repair steps \(\{8,16,24,32\}\), ban depths \(\{1,2,3\}\), and
acceptance thresholds \(\{0.01,0.05,0.10,0.15\}\).
Across all 432 candidates, we fix the initial detection threshold
at \(\tau_0=0.0018304958939552307\) and use the same local event
selector described above. Each policy specifies one or two candidate
configurations at a common repair step.
Two-round policies use distinct ban depths. For each ordered pair
of ban depths, we enumerate all \(4^2\) pairs of acceptance thresholds,
including increasing, equal, and decreasing pairs. The total number
of candidate policies is
\[
|\Lambda| = 4\left(3\times4 + 3\times2\times4^2\right) = 432.
\]
Calibration recoverability labels are constructed from the completed
candidates generated across this grid.

\subsection*{LTT Calibration}

The miss risk is evaluated on recoverable default errors, and the
harm risk on default-correct calibration examples. A miss occurs
when a recoverable error does not trigger search. 
Harm occurs when
the final selected answer is incorrect for a default-correct example.
Candidate acceptance uses the risk score; if no candidate is accepted,
the policy retains the default answer.

For each risk, let \(k\) be the number of observed losses among
\(n\) eligible calibration examples and let \(\alpha\) be the risk
limit. We compute
\[
p =
\begin{cases}
\displaystyle\sum_{j=0}^{k}
\binom{n}{j}\alpha^j(1-\alpha)^{n-j},
& k/n \leq \alpha, \\
1, & k/n > \alpha.
\end{cases}
\]

For Dream, \(\alpha_{\mathrm{miss}}=0.75\),
\(\alpha_{\mathrm{harm}}=0.15\), and \(\delta=0.10\).
A policy passes both tests when both \(p\)-values are at most
\(\delta/(2|\Lambda|)\), which is approximately
\(1.1574 \times 10^{-4}\) for 432 policies.

Of the 432 candidate policies, 139 passed both risk tests. The reported
Dream/SimpleQA policy repairs at step \(16\), with cumulative token
ban depths of \(1\) and \(2\) and acceptance thresholds of \(0.05\) and
\(0.15\) in the first and second rounds, respectively. This policy
achieved the highest calibration utility among the \(139\) certified
policies.

The calibration set contained 62 trajectory-recoverable errors and
87 examples with correct default answers. The reported policy missed
20 of the 62 recoverable errors and changed 2 of the 87 correct
default answers to incorrect answers. The miss and harm \(p\)-values
were \(1.78 \times 10^{-12}\) and \(9.61 \times 10^{-5}\), respectively,
both below the Bonferroni threshold of \(1.16 \times 10^{-4}\).

\end{document}